%% file: main.tex
\documentclass[10pt,twocolumn,letterpaper]{article}

\usepackage{cvpr}              

\input{preamble}
\definecolor{cvprblue}{rgb}{0.21,0.49,0.74}
\usepackage[pagebackref,breaklinks,colorlinks,allcolors=cvprblue]{hyperref}

\def\paperID{37020  } 
\def\confName{CVPR}
\def\confYear{2027}

\usepackage{graphicx}
\usepackage{subcaption}
\usepackage{algorithm}
\usepackage{algpseudocode}

\usepackage{booktabs}
\usepackage{xcolor}
\usepackage{colortbl}

\title{VideoSTORM: Spatio-Temporal Overarching Retro-active Modulation for Action Recognition}

\author{Kevin D. Nguetche ,  \qquad Atif Belal,  \qquad Lilian Hollard,  \qquad Eric Granger,  \qquad Marco Pedersoli\\
LIVIA, Dept. of Systems Engineering, ETS Montreal, Canada \\
International Laboratory on Learning Systems (ILLS)\\
}

\begin{document}
\maketitle
\input{fig/teaser}
\input{sec/0_abstract}    
\input{sec/1_intro}
\input{sec/2_related_work}
\input{sec/3_method}

\input{sec/4_experiments}
\input{sec/X_suppl}

{
    \small
    \bibliographystyle{ieeenat_fullname}
    \bibliography{main}
}


\end{document}

%% file: preamble.tex
\usepackage{cuted} 

\usepackage{currfile} 

\usepackage{caption} 

%% file: fig/teaser.tex
\begin{strip}
\centering
\begin{minipage}[c]{.40\linewidth}\centering
  \includegraphics[width=\linewidth]{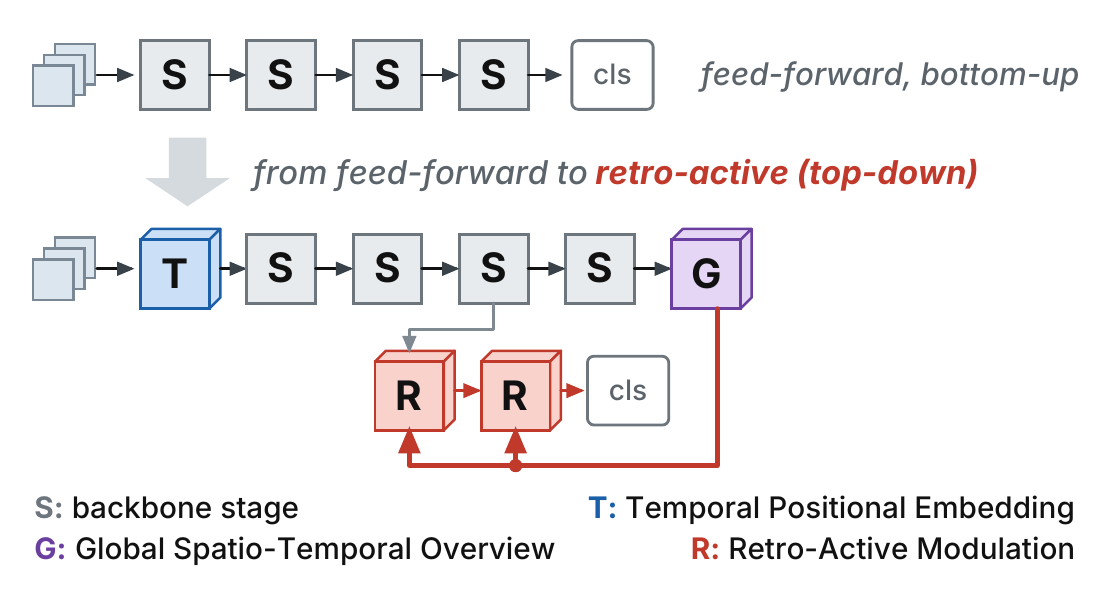}
\end{minipage}\hfill
\begin{minipage}[c]{.54\linewidth}\centering
  \includegraphics[width=\linewidth]{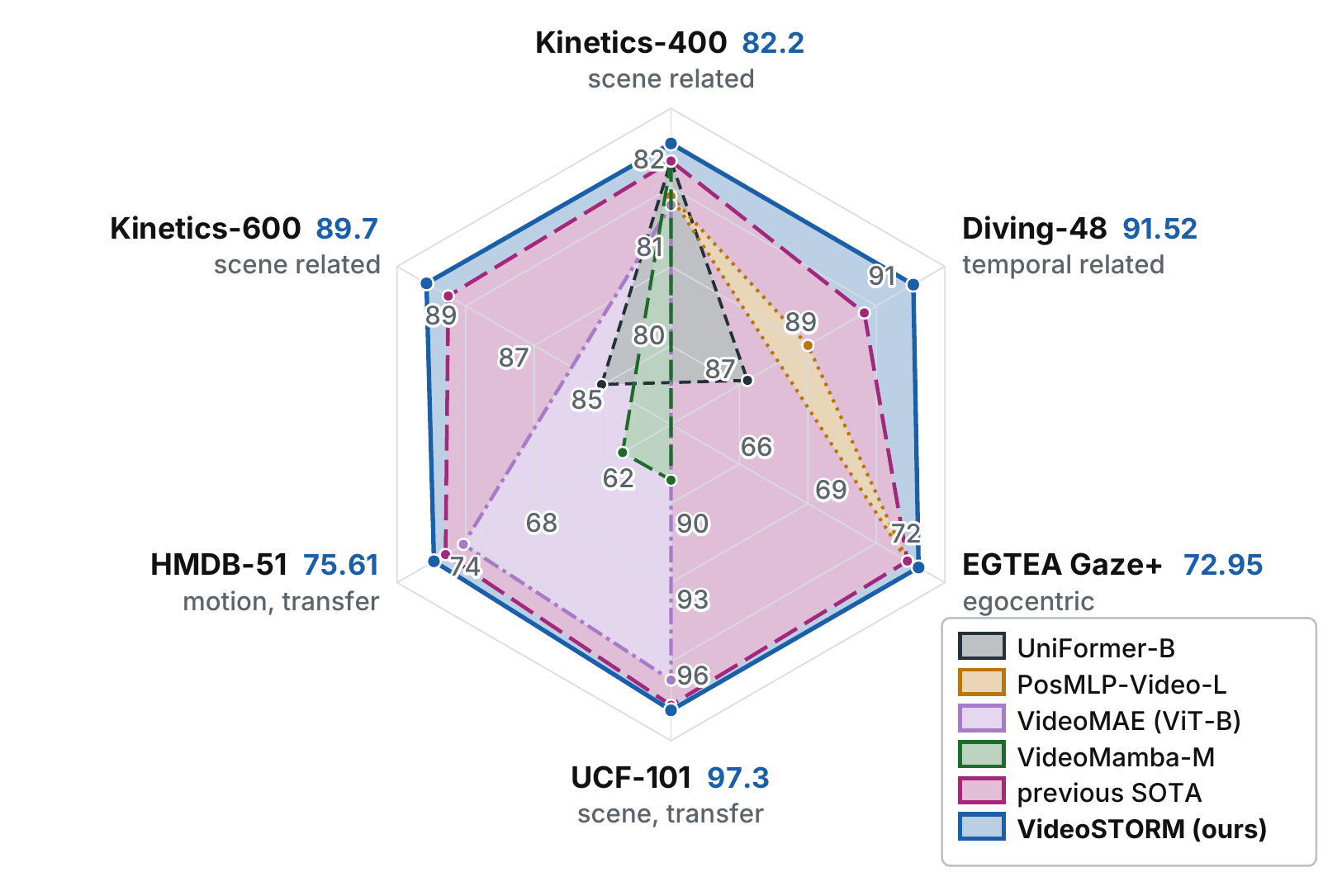}
\end{minipage}
\captionsetup{hypcap=false}
\captionof{figure}{\textbf{VideoSTORM at a glance.}
\textbf{Left:} video backbones are purely feed-forward, extracting local
dynamics with no notion of what the action is. We instead derive a global
spatio-temporal overview at the deepest stage and send it back to modulate a
second pass over mid-level features.
\textbf{Right:} the resulting model is above the best published result on all
six benchmarks, with 91.52\% on Diving-48 and 89.7\% on Kinetics-600 at only
6.19~TFLOPs.}
\captionsetup{hypcap=true}
\label{fig:teaser}
\end{strip}

%% file: sec/0_abstract.tex
\begin{abstract}
Current video recognition architectures rely mostly on bottom-up (feedforward), stimulus-driven processing, which extracts all local dynamics of a scene uniformly. This is essential for capturing fine-grained motion cues, but global context, whether obtained through attention or pooling, is rarely used to revisit the intermediate features that produced it, so local dynamics cannot be re-weighted once the action is understood. To address this, we present VideoSTORM, a hybrid architecture that draws on the strengths of both bottom-up (feedforward) and top-down (feedback) mechanisms. Rather than applying top-down guidance in the early layers, it first builds a rich spatio-temporal representation through robust bottom-up processing, using parallel temporal modeling that preserves the integrity of spatial features. It then applies a feedback modulation mechanism: a global spatio-temporal summary of the action is extracted and fed back to modulate, from the top down, the local representations it was computed from. This targeted interaction lets attention concentrate dynamically on the most relevant trajectories. VideoSTORM achieves state-of-the-art performance on six video recognition benchmarks: Kinetics-600, Kinetics-400, Diving48, HMDB51, UCF101, and EGTEA Gaze+. To the best of our knowledge, it is the first model to reach $91.52\%$ top-$1$ accuracy on Diving48, and the first to reach $89.7\%$ top-$1$ accuracy on Kinetics-600 with less than $10$ TFLOPs (only $6.19$ TFLOPs). Extensive ablations confirm our design choices and show consistent temporal scalability. Our code is included in the supplementary material and will be made publicly available.
\end{abstract}
\vspace{-15pt}

%% file: sec/1_intro.tex
\section{Introduction}
\label{sec:intro}

Action recognition in videos has successively relied on convolutional networks~\cite{Carreira2017QuoVA,Feichtenhofer2018SlowFastNF,Feichtenhofer2020X3DEA}, transformers~\cite{Bertasius2021IsSA,Arnab2021ViViTAV,Liu2021VideoST,Li2021MViTv2IM}, state space models~\cite{Li2024VideoMambaSS,Lu2024SnakesAL} and modern ConvNets~\cite{Liu2022ACF}. These architectures differ in their spatio-temporal mixing operator, but they face two major challenges.

First, they are bottom-up (feedforward): each layer only sees the output of the previous ones, and dynamics are extracted uniformly over the whole scene, without the model knowing which action it is looking at~\cite{Shi2023TopDownVA}. Global context, brought by attention~\cite{Bertasius2021IsSA,Arnab2021ViViTAV,Liu2021VideoST,Dosovitskiy2020AnII}, non-local operators~\cite{Wang2017NonlocalNN} or squeeze-and-excitation-style gates~\cite{Hu2017SqueezeandExcitationN,Li2020TEATE,Hao2022GroupCF}, is computed and consumed within this same pass: it enriches the following layers but rarely revisits the intermediate features that produced it. Local dynamics therefore cannot be re-weighted once the action is understood.

Second, feedback is costly and remains little explored in video. In images, AbSViT~\cite{Shi2023TopDownVA} modulates a bottom-up pass with a top-down signal but goes through the whole network again (from 17.2 to 38.9 GFLOPs for ViT-B), and recurrent feedback networks~\cite{zamir2017feedback,Cao2015LookAT,Cao2019FeedbackCN,Pang2020TDAFTA} add an overhead that OverLoCK~\cite{Lou2025OverLoCKAO} deems unsuitable for modern ConvNet backbones. OverLoCK obtains feedback in a single pass, but for images. In video, the cost is multiplied by the number of frames, and the feedback must itself be spatio-temporal.

Given these considerations, we ask: \textit{can a video architecture re-weight its local dynamics using a spatio-temporal summary of the action, without going through the whole network again?} To answer this question, we introduce VideoSTORM (\textit{Spatio-Temporal Overarching Retro-active Modulation}), a hybrid bottom-up and top-down architecture built on two spatio-temporal modelings (Fig.~\ref{fig:teaser}). STLK (\textit{Spatio-Temporal Large Kernel}), the bottom-up one, extends each stage with a parallel temporal modeling based on dilated kernels. STORM (Spatio-Temporal Overarching Retro-active Modulation), the top-down one, models space and time to modulate local features using a spatio-temporal summary of the action, extracted at the deepest stage.

As shown in Fig.~\ref{fig:teaser}, VideoSTORM reaches state-of-the-art performance on six video recognition benchmarks. Grad-CAM visualizations are shown in Fig.~\ref{fig:gradcam}. Our key contributions are as follows:

\begin{figure}[t]
    \centering
    \includegraphics[width=\columnwidth]{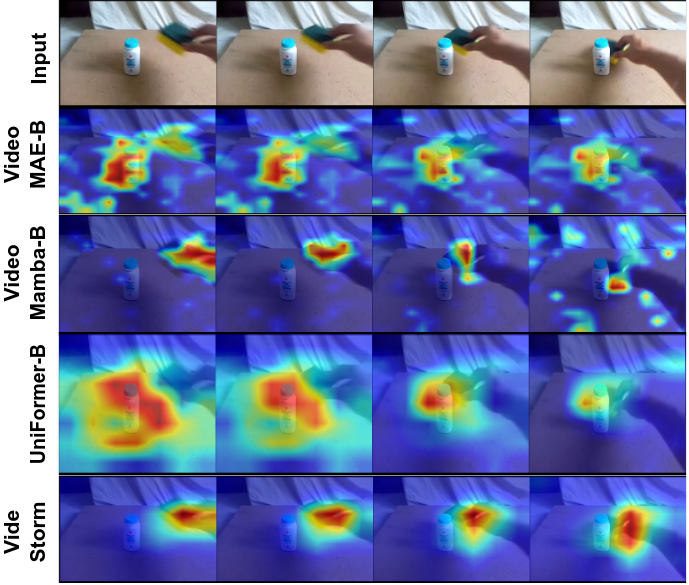}
    \caption{Grad-CAM~\cite{Selvaraju2016GradCAMVE} activation maps on a video of the class ``Pretending to put something behind something'' (four sampled frames, left to right). The baselines (UniFormer-B, VideoMamba-B, VideoMAE-B) tend to follow a salient stimulus, whereas VideoSTORM tends to stay on the gesture throughout the action.}
    \label{fig:gradcam}
    \vspace{-1.pt}
\end{figure}

\begin{itemize}
    \item A hybrid bottom-up and top-down architecture for video recognition, which re-weights local dynamics with a spatio-temporal summary of the action, without going through the whole network again.
    \item Two complementary spatio-temporal modelings: STLK, which introduces time in every stage through a dilated-kernel branch (+1.79 on Diving48 over dense kernels with the same receptive field), and STORM, which modulates local features from the top down (+2.12 on Diving48).
    \item State-of-the-art performance on six benchmarks (Kinetics-600, Kinetics-400, Diving48, HMDB51, UCF101 and EGTEA Gaze+). To the best of our knowledge, VideoSTORM is the first model to reach 91.52\% on Diving48 and the first model with fewer than 10~TFLOPs to reach 89.7\% on Kinetics-600.
\end{itemize}

%% file: sec/2_related_work.tex
\section{Related Work}
\label{sec:related_work}

\noindent\textbf{Video recognition architectures.} The architecture of action recognition models has evolved by lifting the limits of its predecessors. Convolutional networks capture local spatio-temporal patterns efficiently~\cite{tran2015learning,Carreira2017QuoVA,Feichtenhofer2018SlowFastNF,Feichtenhofer2020X3DEA,Tran2017ACL,Huang2021TAdaTC,Lin2018TSMTS,Wang2020TDNTD}, but each layer only sees a small neighborhood: long-range dependencies are reached only by stacking layers~\cite{Wang2017NonlocalNN}. Transformers model them directly through self-attention~\cite{Bertasius2021IsSA,Arnab2021ViViTAV,Liu2021VideoST,Li2021MViTv2IM,Dosovitskiy2020AnII,Li2022UniFormerUT}, at a cost that grows quadratically with the number of spatio-temporal tokens. Two families avoid this cost. State space models reach a linear cost~\cite{gu2023mamba}, but treat tokens as a one-dimensional sequence~\cite{Li2024VideoMambaSS}, with limitations that call for dedicated fixes~\cite{Lu2024SnakesAL,Nguyen2022S4NDMI,Li2024MambaNDSS}. Modern ConvNets enlarge their kernels to see wide at a linear cost~\cite{Liu2022ACF,Ding2022ScalingUY,Liu2022MoreCI,Ding2023UniRepLKNetAU}, and VideoSTORM belongs to this family. Yet all these advances act on the spatio-temporal mixing operator, and two major challenges remain: (i) their computation is bottom-up, the global context being produced and consumed within the same pass~\cite{Bertasius2021IsSA,Arnab2021ViViTAV,Liu2021VideoST,Dosovitskiy2020AnII,Wang2017NonlocalNN,Hu2017SqueezeandExcitationN,Li2020TEATE,Hao2022GroupCF}, without coming back to modulate the local dynamics that produced it; (ii) the feedback that would allow it is costly~\cite{Shi2023TopDownVA,zamir2017feedback,Cao2015LookAT,Cao2019FeedbackCN,Pang2020TDAFTA,Lou2025OverLoCKAO} and little explored in video~\cite{Wang2019SpatialTemporalBT,Sudhakaran2018TopdownAR,Wang2016DeepAN}.

\noindent\textbf{Large kernels in ConvNets.} Large kernels were common in early ConvNets such as AlexNet~\cite{krizhevsky2012imagenet}, but stacks of 3$\times$3 kernels took over after VGG~\cite{simonyan2014very}. They came back with ConvNeXt~\cite{Liu2022ACF}, which uses 7$\times$7 depthwise kernels, then with RepLKNet~\cite{Ding2022ScalingUY}, which scales them to 31$\times$31 and eases optimization with structural re-parameterization~\cite{ding2021repvgg}, and SLaK~\cite{Liu2022MoreCI}, which reaches 51$\times$51 with sparse kernels. The idea has since been carried to 3D sparse convolutions~\cite{chen2023largekernel3d} and to dynamic kernels with adaptive shapes~\cite{Wang2022InternImageEL}. UniRepLKNet~\cite{Ding2023UniRepLKNetAU} studies the architecture around such kernels: because a large kernel can see wide without going deep, it proposes a Dilated Reparam Block, which adds parallel dilated small-kernel branches to a large kernel and merges them at inference, and applies the same backbone to audio, video, point cloud and time-series inputs through modality-specific preprocessing. In video, however, the temporal axis remains handled by small temporal kernels~\cite{Carreira2017QuoVA,Feichtenhofer2018SlowFastNF,Feichtenhofer2020X3DEA,Tran2017ACL} or lightweight operators~\cite{Li2020TEATE,Huang2021TAdaTC,Lin2018TSMTS,Wang2020TDNTD}. Dilation enlarges the receptive field without extra parameters~\cite{yu2015multi} and has proven effective along the temporal axis of sequence models~\cite{bai2018empirical}, yet, to our knowledge, it has not been used to give every stage of a video ConvNet a large temporal receptive field. This is the role of STLK, which extends each stage with a parallel temporal branch of dilated kernels.

\noindent\textbf{Global context and feedback.} Global context reaches convolutional features through non-local operators, which recompute a local response as a weighted sum over all spatio-temporal positions~\cite{Wang2017NonlocalNN}, and through squeeze-and-excitation gates, which recalibrate channels from a global summary~\cite{Hu2017SqueezeandExcitationN}, an idea extended to video by TEA~\cite{Li2020TEATE} and Group Contextualization~\cite{Hao2022GroupCF}. Feedback goes further by letting high-level information act on lower-level features. It was first explored with recurrent networks~\cite{zamir2017feedback,Cao2015LookAT,Cao2019FeedbackCN,Pang2020TDAFTA}, whose overhead and poor fit with modern ConvNets are pointed out by OverLoCK~\cite{Lou2025OverLoCKAO}, while feature pyramids add a top-down path for dense prediction~\cite{Lin2016FeaturePN}. AbSViT~\cite{Shi2023TopDownVA} guides each self-attention module with a top-down signal derived from a task prior, but runs the network twice (from $17.2$ to $38.9$ GFLOPs for ViT-B). OverLoCK~\cite{Lou2025OverLoCKAO} obtains the feedback in a single pass: a lightweight sub-network produces a coarse overview of the image, which then guides a fine-examination sub-network. Both works address images. In video, related mechanisms remain scarce and differ from ours: TA-VLAD~\cite{Sudhakaran2018TopdownAR} weights frame features with class activation maps from a separate image CNN before a recurrent aggregation, STBTA~\cite{Wang2019SpatialTemporalBT} inserts an hourglass-style bottom-up top-down attention module in a feedforward pipeline, and DANN~\cite{Wang2016DeepAN} interleaves recurrent layers with 3D convolutions to collect context from the first layer. To our knowledge, none re-weights the local features of a video backbone with a spatio-temporal summary of the action in a single pass, which is what STORM does.

%% file: sec/3_method.tex
\section{Method}
\label{sec:method}

VideoSTORM processes a clip in a single forward pass. We first present the overall architecture (Sec.~\ref{sec:overall}), then its two spatio-temporal modelings: STLK, which is bottom-up (Sec.~\ref{sec:stlk}), and STORM, which is top-down (Sec.~\ref{sec:storm}).

\subsection{Overall Architecture}
\label{sec:overall}

\begin{figure}[t]
  \centering
  \includegraphics[width=\linewidth]{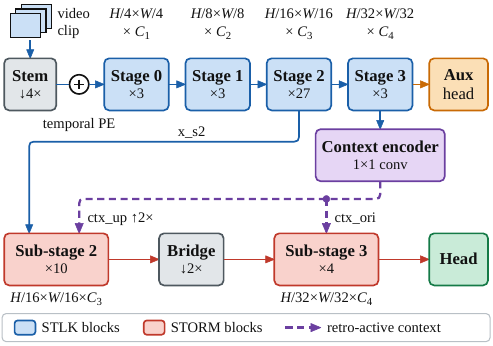}
  \caption{\textbf{Overall architecture of VideoSTORM.} STLK blocks build
  spatio-temporal features bottom-up. The deepest stage summarizes the whole
  clip into a deep context, which STORM sub-stages use to modulate the local
  features (dashed).}
  \label{fig:overall}
\end{figure}

Fig.~\ref{fig:overall} shows the architecture. Let $\mathbf{x}\in\mathbb{R}^{T\times 3\times H\times W}$ be an input clip. Its $T$ frames go through the network in parallel, and only the operations of Sec.~\ref{sec:stlk} and Sec.~\ref{sec:storm} exchange information across frames. A convolutional stem (resolution divided by $4$) produces the features of each frame. A learned \textit{temporal embedding} $\mathbf{e}\in\mathbb{R}^{T\times C_1}$ is then added at every spatial position of the corresponding frame:
\begin{equation}
  F_a=\mathrm{Stem}(\mathbf{x})+\mathbf{e}.
\end{equation}
It gives the network the order of the frames from the input on. For another clip length, it is linearly interpolated. Four stages of $(3,3,27,3)$ STLK blocks, with widths $(C_1,C_2,C_3,C_4)=(128,256,512,1024)$, transform $F_a$ into $F_0,\dots,F_3$, and the resolution is divided by $2$ between consecutive stages.

\begin{figure*}[t]
  \centering
  \begin{subfigure}[b]{0.69\textwidth}
    \includegraphics[width=\linewidth]{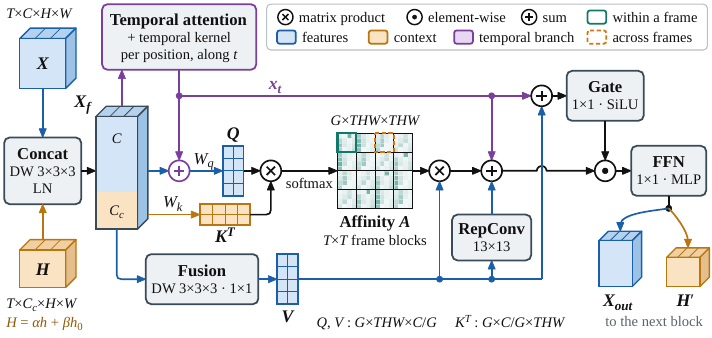}
    \caption{STORM block}
    \label{fig:storm_block}
  \end{subfigure}\hfill
  \begin{subfigure}[b]{0.30\textwidth}
    \includegraphics[width=\linewidth]{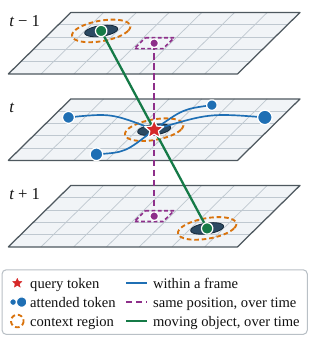}
    \caption{Dependencies of a query token}
    \label{fig:storm_deps}
  \end{subfigure}
  \caption{\textbf{STORM modulates local features with a spatio-temporal
  summary of the clip.} (a)~In each block, the deep context guides temporal and
  spatio-temporal attention, the latter including spatial attention within
  each frame. (b)~A query token thus reaches
  three types of dependencies, including a moving object across time.}
  \label{fig:storm}
\end{figure*}

The last stage sees the whole clip at the lowest resolution. A context encoder ($1{\times}1$ convolution) extracts from it a \textit{deep context} $\mathbf{c}=\mathrm{Conv}_{1\times1}(F_3)$ with $C_c=C_4/4$ channels. Two STORM sub-stages, of $10$ and $4$ blocks and separated by a bridge (convolution of stride $2$), start from the features $F_2$, at resolutions $1/16$ and $1/32$. In each of them, every block is modulated by $\mathbf{c}$ (upsampled by a factor of $2$ for the first sub-stage). A head ($1{\times}1$ convolution, BN, SiLU, spatial pooling, linear layer) outputs the logits of each frame. Their average over the $T$ frames gives the prediction, which is trained with a cross-entropy loss. Classification is therefore performed on the modulated features, not on those of the last stage. During training only, an auxiliary head (batch normalization, spatial pooling, linear layer) classifies the features $F_3$ of the last stage, and is supervised by a second cross-entropy loss $\mathcal{L}_{\mathrm{aux}}$. The total loss is $\mathcal{L}=\mathcal{L}_{\mathrm{main}}+\lambda\,\mathcal{L}_{\mathrm{aux}}$, and the auxiliary head is discarded at inference.

\subsection{Spatio-Temporal Large Kernel (STLK) Blocks}
\label{sec:stlk}

Each STLK block models space and time in parallel. Let $X\in\mathbb{R}^{T\times C\times H\times W}$ be its input.

\noindent\textbf{Temporal branch.} At each spatial position $(i,j)$, it applies to the series $(X_{1,:,i,j},\dots,X_{T,:,i,j})$ a 1D depthwise convolution along $T$, whose weights are shared by all positions. For $T=16$, the kernel spans $k_t=15$ frames, almost the whole clip: from the first stages on, a block relates distant frames. This kernel is decomposed into five dilated branches, with kernel sizes $[5,7,3,3,3]$ and dilations $[1,2,3,5,7]$, whose largest effective extent is $15$ frames. Each branch has its own normalization. At inference, they are merged into a single convolution of kernel size $15$, at no additional cost.

\noindent\textbf{Spatial branch.} In parallel, a depthwise convolution with a large kernel (up to $13\times13$) captures the spatial context within each frame. It follows the dilated reparameterization of~\cite{Ding2023UniRepLKNetAU}: small dilated kernels are learned in parallel and merged into a single kernel at inference.

\noindent\textbf{Fusion.} Both branches receive the same input and are summed before the channel attention (SE) and the FFN:
\begin{equation}
  Y = X+\mathrm{FFN}\big(\mathrm{SE}\big(\mathrm{DW}_s(X)+\mathrm{DW}_t(X)\big)\big),
  \label{eq:stlk}
\end{equation}
where $\mathrm{DW}_s$ and $\mathrm{DW}_t$ are the spatial and temporal branches. Compared with a purely spatial block, it only adds a 1D depthwise convolution.

Stacked, STLK blocks build spatio-temporal representations from the bottom up. This computation is strictly bottom-up, however: no deep stage informs the earlier ones. This is the role of STORM.

\subsection{Spatio-Temporal Overarching Retro-active Modulation (STORM)}
\label{sec:storm}

STORM exploits the fact that the last stage sees the whole clip. The deep context $\mathbf{c}$ is a spatio-temporal summary of it, which guides the local features of the sub-stages.

\noindent\textbf{STORM block.} The block is shown in Fig.~\ref{fig:storm_block}. It receives local features $X\in\mathbb{R}^{T\times C\times H\times W}$ and the context $H\in\mathbb{R}^{T\times C_c\times H\times W}$. They are concatenated, then mixed locally by a $3{\times}3{\times}3$ depthwise convolution (as in~\cite{Li2022UniFormerUT}) followed by a normalization, which gives $X_f$. Three paths then compute the modulation:
\begin{enumerate}
  \item \textit{Temporal attention per position.} At each spatial position, the local features query the context along $T$: queries come from the local features and keys from the context, with learned temporal positional terms and a relative-position bias. Together with a temporal kernel of the same form as in the STLK block, it produces $x_t$.
  \item \textit{Spatio-temporal attention.} The queries are $Q=W_q(X_f^{\mathrm{loc}}+x_t)$, enriched by the result of the previous path. The keys $K=W_k(X_f^{\mathrm{ctx}})$ come from the context, and the values $V$ from the local features after a local spatio-temporal mixing. This softmax attention, $A=\mathrm{softmax}(QK^\top/\sqrt{d})$, relates positions within each frame (spatial attention) and across frames.
  \item \textit{Large-kernel branch.} A $13\times13$ convolution, with the same reparameterization as in Sec.~\ref{sec:stlk}, is applied to $V$.
\end{enumerate}
The three outputs are summed with $x_t$ and go through SE. They are then modulated by a gate computed from $V+x_t$, so that the gate sees the temporal signal it modulates. An FFN completes the block. Its output is split into new local features $X'$ and a refined context $H'$, which are passed to the next block. Algorithm~\ref{alg:storm} summarizes a STORM sub-stage, where $\alpha_\ell$ and $\beta_\ell$ are learned per-channel scales.

\noindent\textbf{Dependencies reached by the modulation.} The three paths reach three types of dependencies (Fig.~\ref{fig:storm_deps}). Positions of the same frame are related by spatial attention (the $H\!W\times H\!W$ blocks of the affinity matrix). A given position is followed through time by the temporal attention. Finally, the spatio-temporal attention relates a moving object to itself from one frame to another, even when its position changes: a dependency that neither a spatial attention nor a temporal attention can express alone. In all three cases, the deep context steers the keys, and therefore what each position looks for.

\begin{algorithm}[t]
\caption{STORM sub-stage}
\label{alg:storm}
\small
\begin{algorithmic}[1]
\Require local features $X$, incoming context $H$, deep context $H_0$, number of blocks $L$
\Ensure modulated features $X$, refined context $H$
\For{$\ell = 1,\dots,L$}
  \If{not the first block of the network}
    \State $H \leftarrow \alpha_\ell\odot H+\beta_\ell\odot H_0$ \Comment{context refresh}
  \EndIf
  \State $X_f \leftarrow \mathrm{LN}\big(\mathrm{DW}_{3\times3\times3}([X;H])\big)$ \Comment{local mixing}
  \State $x_t \leftarrow \mathrm{TemporalAttn}(X_f^{\mathrm{loc}},X_f^{\mathrm{ctx}})+\mathrm{DW}_t(X_f^{\mathrm{loc}})$
  \State $V \leftarrow \mathrm{Fusion}(X_f)$
  \State $Q \leftarrow W_q(X_f^{\mathrm{loc}}+x_t)$, $K \leftarrow W_k(X_f^{\mathrm{ctx}})$
  \State $x_a \leftarrow W_o\,\mathrm{softmax}\big(QK^\top/\sqrt{d}\big)\,V$ \Comment{spatio-temporal attention}
  \State $x_{\mathrm{agg}} \leftarrow x_a+\mathrm{RepConv}_{13\times13}(V)+x_t$
  \State $g \leftarrow \mathrm{SiLU}\big(W_g(V+x_t)\big)$
  \State $[X;H] \leftarrow X_f+W_p\big(g\odot \mathrm{SE}(x_{\mathrm{agg}})\big)$
  \State $[X;H] \leftarrow [X;H]+\mathrm{FFN}([X;H])$
\EndFor
\State \Return $X$, $H$
\end{algorithmic}
\end{algorithm}

\noindent\textbf{Positioning.} Feeding a deep context back to earlier layers has been studied for images~\cite{Lou2025OverLoCKAO}. STORM extends it to video, where the context must guide both space and time, through spatial, temporal and spatio-temporal attention, all steered by the deep context.

%% file: sec/4_experiments.tex
\section{Experiments}
\label{sec:experiments}

\subsection{Experimental Setup}
\label{sec:setup}

\noindent\textbf{Datasets.} We evaluate VideoSTORM on six benchmarks. Kinetics-600 (K600)~\cite{k600} comprises $600$ action classes. Kinetics-400 (K400)~\cite{kinetics} comprises about $240$k training videos and $20$k validation videos across $400$ classes. Diving48~\cite{li2018resound} is a temporal and challenging dataset of diving videos, with about $15{,}000$ training and $2{,}000$ test videos. Actions are distinguished only by the movement of the diver, the background remaining nearly constant, which requires robust temporal modeling. As shown by~\cite{wang2021bevt}, disrupting temporal information on this dataset, either through random shuffling of the frames or single-frame evaluation, causes accuracy drops of up to ${\sim}33.6\%$ and ${\sim}70.2\%$ respectively. UCF101~\cite{soomro2012ucf101} contains $13{,}320$ videos from $101$ categories, and HMDB51~\cite{kuehne2011hmdb} contains $6{,}766$ videos from $51$ categories. Both datasets provide three training/testing splits, and we report the average top-1 accuracy over the $3$ splits. Finally, EGTEA Gaze+~\cite{li2018eye} gathers first-person videos covering $106$ action classes.

\vspace{.2em}
\noindent\textbf{Implementation Details.} VideoSTORM is trained with AdamW (weight decay $0.05$), a learning rate of $8{\times}10^{-4}$, a warmup of $5$ epochs followed by a cosine decay, gradient clipping at $1.0$, and a drop path rate of $0.1$. The effective batch size is $256$: $8$ videos per GPU on $4$ GPUs, with $8$ gradient accumulation steps. Parameters inherited from pretrained weights use a learning rate ten times lower ($8{\times}10^{-5}$) than randomly initialized parameters. Training lasts $30$ epochs on K600 and K400, and $120$ epochs on Diving48, UCF101, HMDB51, and EGTEA Gaze+. The auxiliary head is supervised with $\lambda{=}1$ on all datasets, except on Diving48 where it is disabled ($\lambda{=}0$); its effect is studied in Sec.~\ref{sec:ablation}. We use mixup ($0.8$), cutmix ($1.0$, switch probability $0.5$), label smoothing of $0.1$, color jitter of $0.8$, grayscale conversion of $0.2$, and horizontal flip of $0.5$. Training uses bfloat16 mixed precision with synchronized BatchNorm, on $4$ NVIDIA A100 GPUs with $40$GB of memory (two AMD EPYC 7413 processors).

Frames are sampled uniformly over the video in the manner of TSN, at resolution $224^2$. At inference, we use $16$ frames on K600, K400, Diving48, and EGTEA Gaze+, and $8$ frames on HMDB51 and UCF101. Views are denoted \textit{frames}$\times$\textit{crops}$\times$\textit{clips}: $16{\times}3{\times}4$ on K600 and K400, $16{\times}1{\times}1$ on Diving48 and EGTEA Gaze+, and $8{\times}3{\times}1$ on HMDB51 and UCF101. Final predictions average the softmax probabilities over all views. The initialization weights are given in the Pretrain column of Tabs.~\ref{tab:sota_k600}, \ref{tab:sota_k400}, and~\ref{tab:sota_hmdb_ucf}.

\subsection{Comparison with the State of the Art}
\label{sec:sota}

We compare VideoSTORM with the state of the art on each of the six benchmarks (Tabs.~\ref{tab:sota_k600}, \ref{tab:sota_diving48}, \ref{tab:sota_k400}, \ref{tab:sota_hmdb_ucf}, and~\ref{tab:sota_egtea}). Where applicable, the tables specify the pretraining of each method.

\noindent\textbf{Kinetics-600.} On K600 (Tab.~\ref{tab:sota_k600}), VideoSTORM reaches $89.7\%$ top-1 with only $6.19$ TFLOPs, while using only ImageNet-21K as pretraining. To the best of our knowledge, it is the first model under $10$ TFLOPs to reach this level. Among methods of comparable cost, it outperforms UniFormer-B~\cite{Li2022UniFormerUT} ($84.9\%$, $3.11$ TFLOPs) by $4.8$ points and MViTv2-B~\cite{Li2021MViTv2IM} ($85.5\%$, $1.03$ TFLOPs) by $4.2$ points. It also outperforms much larger models. It surpasses MViTv2-L~\cite{Li2021MViTv2IM} ($87.5\%$, $33.94$ TFLOPs, ImageNet-21K) by $2.2$ points with $5.5{\times}$ less computation. It surpasses VideoMAE V2-H~\cite{wang2023videomae} ($88.3\%$, $17.88$ TFLOPs) by $1.4$ points and VideoMAE V2-g~\cite{wang2023videomae} ($88.8\%$, $38.16$ TFLOPs) by $0.9$ points, with $2.9{\times}$ and $6.2{\times}$ less computation, even though these models rely on Hybrid+K710 pretraining. Finally, it surpasses UniFormerV2-L/14~\cite{li2023uniformerv2} ($89.1\%$, $18.80$ TFLOPs), pretrained with CLIP+K710, by $0.6$ points with $3.0{\times}$ less computation.

\begin{table}[t]
\centering
\footnotesize
\setlength{\tabcolsep}{3pt}
\caption{Comparison with the state of the art on Kinetics-600. Views are given as frames$\times$crops$\times$clips.}
\label{tab:sota_k600}
\resizebox{\columnwidth}{!}{%
\begin{tabular}{llccc}
\toprule
Method & Pretrain & Top-1 & Views & TFLOPs \\
\midrule
SlowFast R101-NL~\cite{Feichtenhofer2018SlowFastNF} & -- & $81.8$ & $16{\times}3{\times}10$ & $7.02$ \\
X3D-XL~\cite{Feichtenhofer2020X3DEA} & -- & $81.9$ & $16{\times}3{\times}10$ & $1.45$ \\
TimeSformer-L~\cite{Bertasius2021IsSA} & IN-21K & $82.2$ & $96{\times}3{\times}1$ & $7.14$ \\
ViViT-L FE~\cite{Arnab2021ViViTAV} & -- & $82.9$ & --${\times}3{\times}1$ & $11.94$ \\
MoViNet-A6~\cite{movienet} & -- & $83.5$ & $120{\times}1{\times}1$ & $0.39$ \\
Swin-B~\cite{Liu2021VideoST} & IN-21K & $84.0$ & $32{\times}3{\times}4$ & $3.38$ \\
X-ViT~\cite{x_vit} & IN-21K & $84.5$ & $16{\times}3{\times}1$ & $0.85$ \\
UniFormer-B~\cite{Li2022UniFormerUT} & IN-1K & $84.9$ & $32{\times}3{\times}4$ & $3.11$ \\
MViTv2-B~\cite{Li2021MViTv2IM} & -- & $85.5$ & $32{\times}1{\times}5$ & $1.03$ \\
MaskFeat~\cite{maskfeat} & -- & $86.4$ & --${\times}10{\times}1$ & $3.77$ \\
MViTv2-L ($312^2$)~\cite{Li2021MViTv2IM} & IN-21K & $87.5$ & $40{\times}3{\times}4$ & $33.94$ \\
VideoMAE V2-H~\cite{wang2023videomae} & Hybrid+K710 & $88.3$ & $16{\times}3{\times}5$ & $17.88$ \\
VideoMAE V2-g~\cite{wang2023videomae} & Hybrid+K710 & $88.8$ & $16{\times}3{\times}5$ & $38.16$ \\
UniFormerV2-L/14 (frozen, $336^2$)~\cite{li2023uniformerv2} & CLIP+K710 & $89.1$ & $32{\times}3{\times}1$ & $18.80$ \\
\midrule
\rowcolor{gray!20}
\textbf{VideoSTORM (ours)} & \textbf{IN-21K} & $\mathbf{89.7}$ & $16{\times}3{\times}4$ & $\mathbf{6.19}$ \\
\bottomrule
\end{tabular}}
\end{table}

\noindent\textbf{Diving48.} Tab.~\ref{tab:sota_diving48} shows that VideoSTORM establishes the best result among all compared methods on Diving48, with $91.52\%$ top-1 and a single view ($16{\times}1{\times}1$). To the best of our knowledge, it is the first model to reach this level. It outperforms VideoMogaNet-B~\cite{nguetche2026spatio} ($90.30\%$), the strongest of the other methods, by $1.2$ points, and PosMLP-Video-L~\cite{Hao2024PosMLPVideoSA} ($88.9\%$) by $2.6$ points. It also outperforms TFCNet~\cite{zhang2022tfcnet} and StructViT-B-4-1~\cite{kim2024learning} ($88.3\%$) by $3.2$ points, ORViT TimeSformer~\cite{herzig2022object} ($88.0\%$) by $3.5$ points, and UniFormer-B~\cite{Li2022UniFormerUT} ($87.4\%$) by $4.1$ points, all of which use $32{\times}3{\times}1$ views. Since actions on Diving48 are distinguished only by the fine movement of the diver against a nearly static background, this result shows the ability of VideoSTORM to model fine-grained temporal dynamics, consistent with the gains of STLK and STORM on this dataset (Sec.~\ref{sec:ablation}).

\begin{table}[t]
\centering
\footnotesize
\setlength{\tabcolsep}{3pt}
\caption{Comparison with the state of the art on Diving48. Views are given as frames$\times$crops$\times$clips. $^{*}$: reproduced by~\cite{kim2024learning}. $^{\dagger}$: trained with additional bounding-box annotations.}
\label{tab:sota_diving48}
\begin{tabular}{lcc}
\toprule
Method & Views & Top-1 \\
\midrule
SlowFast-R101~\cite{Feichtenhofer2018SlowFastNF} & $(64{+}16){\times}3{\times}1$ & $77.6$ \\
AIA(TSM)~\cite{hao2022attention} & $8{\times}1{\times}1$ & $79.4$ \\
SViT-DD~\cite{ben2022bringing} & -- & $79.8$ \\
TimeSformer-L~\cite{Bertasius2021IsSA} & $96{\times}3{\times}1$ & $81.0$ \\
TQN~\cite{zhang2021temporal} & all frames & $81.8$ \\
RSANet-R50~\cite{rsanet} & $16{\times}1{\times}2$ & $84.2$ \\
VIMPAC~\cite{tan2021vimpac} & --${\times}3{\times}10$ & $85.5$ \\
UniFormer-B$^{*}$~\cite{Li2022UniFormerUT} & $32{\times}3{\times}1$ & $87.4$ \\
GC-TDN~\cite{Hao2022GroupCF} & $16{\times}1{\times}1$ & $87.6$ \\
StructViT-B-4-2~\cite{kim2024learning} & $32{\times}3{\times}1$ & $87.8$ \\
ORViT TimeSformer$^{\dagger}$~\cite{herzig2022object} & $32{\times}3{\times}1$ & $88.0$ \\
TFCNet~\cite{zhang2022tfcnet} & $32{\times}3{\times}1$ & $88.3$ \\
StructViT-B-4-1~\cite{kim2024learning} & $32{\times}3{\times}1$ & $88.3$ \\
PosMLP-Video-L~\cite{Hao2024PosMLPVideoSA} & $16{\times}1{\times}1$ & $88.9$ \\
\midrule
\multicolumn{3}{c}{\textit{Modern ConvNet}} \\
\midrule
VideoMogaNet-B~\cite{nguetche2026spatio} & $16{\times}1{\times}1$ & $90.30$ \\
\rowcolor{gray!20}
\textbf{VideoSTORM (ours)} & $16{\times}1{\times}1$ & $\mathbf{91.52}$ \\
\bottomrule
\end{tabular}
\end{table}

\noindent\textbf{Kinetics-400.} With $82.2\%$ top-1 on K400 (Tab.~\ref{tab:sota_k400}), VideoSTORM outperforms UniFormer-B~\cite{Li2022UniFormerUT} ($82.0\%$) by $0.2$ points, MTV-B~\cite{yan2022multiview} ($81.8\%$) by $0.4$ points, PosMLP-Video-L~\cite{Hao2024PosMLPVideoSA} ($81.6\%$) by $0.6$ points, and Swin-B~\cite{Liu2021VideoST} ($80.6\%$) by $1.6$ points. We report the performance of UniFormerV2~\cite{li2023uniformerv2} and VideoMAE V2~\cite{wang2023videomae} at $16$ frames; with $32$ and $64$ frames and very large pretraining, these methods reach $90\%$ on this dataset.

\begin{table}[t]
\centering
\footnotesize
\setlength{\tabcolsep}{3pt}
\caption{Comparison with the state of the art on Kinetics-400. Views are given as frames$\times$crops$\times$clips.}
\label{tab:sota_k400}
\begin{tabular}{lccc}
\toprule
Method & Pretrain & Top-1 & Views \\
\midrule
\multicolumn{4}{c}{\textit{CNNs}} \\
\midrule
TSM~\cite{Lin2018TSMTS} & IN-1K & $74.7$ & $16{\times}1{\times}10$ \\
TDN-R101~\cite{Wang2020TDNTD} & IN-1K & $78.5$ & $16{\times}3{\times}10$ \\
GC-TDN-R50~\cite{Hao2022GroupCF} & IN-1K & $78.8$ & $16{\times}3{\times}10$ \\
SlowFast101+NL~\cite{Feichtenhofer2018SlowFastNF} & -- & $79.8$ & $80{\times}3{\times}10$ \\
X3D-XXL~\cite{Feichtenhofer2020X3DEA} & -- & $80.4$ & --${\times}3{\times}10$ \\
\midrule
\multicolumn{4}{c}{\textit{Transformers}} \\
\midrule
MViT-B~\cite{fan2021multiscale} & -- & $80.2$ & $32{\times}1{\times}5$ \\
Mformer-L~\cite{patrick2021keeping} & IN-21K & $80.2$ & $32{\times}3{\times}10$ \\
ViViT-L/16$\times$2~\cite{Arnab2021ViViTAV} & IN-21K & $80.6$ & $16{\times}3{\times}4$ \\
Swin-B~\cite{Liu2021VideoST} & IN-1K & $80.6$ & $32{\times}3{\times}4$ \\
TimeSformer-L~\cite{Bertasius2021IsSA} & IN-21K & $80.7$ & $96{\times}3{\times}1$ \\
MViTv2-S~\cite{Li2021MViTv2IM} & -- & $81.0$ & $16{\times}1{\times}4$ \\
VideoMAE-B~\cite{tong2022videomae} & -- & $81.5$ & $16{\times}3{\times}5$ \\
MTV-B~\cite{yan2022multiview} & IN-21K & $81.8$ & $32{\times}3{\times}4$ \\
UniFormer-B~\cite{Li2022UniFormerUT} & IN-1K & $82.0$ & $16{\times}1{\times}4$ \\
VideoMAE V2-g~\cite{wang2023videomae} & Hybrid+K710 & $88.5$ & $16{\times}3{\times}5$ \\
UniFormerV2-L/14~\cite{li2023uniformerv2} & CLIP+K710 & $89.1$ & $16{\times}3{\times}4$ \\
\midrule
\multicolumn{4}{c}{\textit{MLPs}} \\
\midrule
MorphMLP-B~\cite{Zhang2021MorphMLPAE} & IN-1K & $80.8$ & $32{\times}1{\times}4$ \\
MLP-3D-L~\cite{Qiu2022MLP3DAM} & IN-1K & $81.4$ & $64{\times}3{\times}4$ \\
PosMLP-Video-L~\cite{Hao2024PosMLPVideoSA} & IN-1K & $81.6$ & $16{\times}3{\times}4$ \\
\midrule
\multicolumn{4}{c}{\textit{Modern ConvNet}} \\
\midrule
\rowcolor{gray!20}
\textbf{VideoSTORM (ours)} & IN-21K & $\mathbf{82.2}$ & $16{\times}3{\times}4$ \\
\bottomrule
\vspace{-3.em}
\end{tabular}
\end{table}

\noindent\textbf{UCF101.} Concerning UCF101 (Tab.~\ref{tab:sota_hmdb_ucf}), VideoSTORM reaches $97.3\%$ top-1, the best accuracy among the compared methods, at $0.770$ TFLOPs with $3$ views. It outperforms VideoMogaNet-B~\cite{nguetche2026spatio} ($97.1\%$, $0.953$ TFLOPs with $12$ views) by $0.2$ points and VideoMAE~\cite{tong2022videomae} ($96.1\%$) by $1.2$ points. It also outperforms VideoMambaPro-M~\cite{Lu2024SnakesAL} ($91.6\%$) by $5.7$ points.

\begin{table}[t]
\centering
\footnotesize
\setlength{\tabcolsep}{3pt}
\caption{Comparison with the state of the art on HMDB51 and UCF101. Views are given as frames$\times$crops$\times$clips. $^{\dagger}$: results reproduced by~\cite{Li2024MambaNDSS}.}
\label{tab:sota_hmdb_ucf}
\resizebox{\columnwidth}{!}{%
\begin{tabular}{llcccc}
\toprule
Method & Pretrain & HMDB51 & UCF101 & Views & TFLOPs \\
\midrule
VideoSwin-T$^{\dagger}$~\cite{Liu2021VideoST} & IN-1K & $53.0$ & $88.3$ & $32{\times}3{\times}4$ & -- \\
VideoSwin-S$^{\dagger}$~\cite{Liu2021VideoST} & IN-1K & $58.1$ & $88.7$ & $32{\times}3{\times}4$ & -- \\
VideoMamba-M~\cite{Li2024VideoMambaSS} & IN-1K & $60.8$ & $88.2$ & $16{\times}3{\times}4$ & $2.400$ \\
Mamba-ND~\cite{Li2024MambaNDSS} & IN-1K & $60.9$ & $89.6$ & $32{\times}3{\times}4$ & -- \\
VideoMambaPro-M~\cite{Lu2024SnakesAL} & IN-1K & $63.2$ & $91.6$ & $16{\times}3{\times}4$ & $2.200$ \\
VideoMamba~\cite{park2024videomamba} & K400 & $68.6$ & -- & $16{\times}3{\times}5$ & $0.510$ \\
VideoMAE (ViT-B)~\cite{tong2022videomae} & K400 & $73.3$ & $96.1$ & $16{\times}3{\times}10$ & $5.400$ \\
\midrule
\multicolumn{6}{c}{\textit{Modern ConvNet}} \\
\midrule
S4ND$^{\dagger}$~\cite{Nguyen2022S4NDMI} & IN-1K & $56.6$ & $69.3$ & $32{\times}3{\times}4$ & -- \\
Das \textit{et al.}-B~\cite{das2026learning} & K400 & $74.6$ & $95.6$ & $8{\times}1{\times}8$ & -- \\
VideoMogaNet-B~\cite{nguetche2026spatio} & K400 & $74.7$ & $97.1$ & $8{\times}3{\times}4$ & $0.953$ \\
\rowcolor{gray!20}
\textbf{VideoSTORM (ours)} & \textbf{K400} & $\mathbf{75.61}$ & $\mathbf{97.3}$ & $8{\times}3{\times}1$ & $\mathbf{0.770}$ \\
\bottomrule
\end{tabular}}
\end{table}

\noindent\textbf{HMDB51.} On HMDB51 (Tab.~\ref{tab:sota_hmdb_ucf}), VideoSTORM reaches $75.61 \pm 0.5\%$ averaged over the three splits, the best accuracy among the compared methods. It outperforms VideoMogaNet-B~\cite{nguetche2026spatio} ($74.7\%$) by $0.9$ points and VideoMAE~\cite{tong2022videomae} ($73.3\%$) by $2.3$ points, at a $7.0{\times}$ lower cost for the latter. It also outperforms VideoMamba~\cite{park2024videomamba} ($68.6\%$) by $7.0$ points.

\noindent\textbf{EGTEA Gaze+.} VideoSTORM obtains $72.95\%$ top-1 on EGTEA Gaze+ (Tab.~\ref{tab:sota_egtea}) with a single view ($16{\times}1{\times}1$), the best result among the compared methods. It outperforms PosMLP-Video-L~\cite{Hao2024PosMLPVideoSA} ($72.5\%$), the strongest of the other methods, by $0.45$ points. It also outperforms GC-TSM~\cite{Hao2022GroupCF} ($66.5\%$), the best CNN, by $6.45$ points, and LAPS~\cite{zhang2021token} ($66.1\%$), the best Transformer, by $6.85$ points. For this dataset, VideoSTORM is initialized with the weights pretrained on K600.

\begin{table}[t]
\centering
\footnotesize
\setlength{\tabcolsep}{3pt}
\caption{Comparison with the state of the art on EGTEA Gaze+. Views are given as frames$\times$crops$\times$clips.}
\label{tab:sota_egtea}
\begin{tabular}{lcc}
\toprule
Method & Views & Top-1 \\
\midrule
\multicolumn{3}{c}{\textit{CNNs}} \\
\midrule
SAP~\cite{wang2020symbiotic} & $64{\times}1{\times}1$ & $64.1$ \\
GST-R50~\cite{luo2019grouped} & $8{\times}1{\times}1$ & $64.4$ \\
AIA(TSM)~\cite{hao2022attention} & $8{\times}1{\times}1$ & $64.7$ \\
GC-TSM~\cite{Hao2022GroupCF} & $8{\times}1{\times}1$ & $66.5$ \\
\midrule
\multicolumn{3}{c}{\textit{Transformers}} \\
\midrule
ViT (Video)~\cite{Dosovitskiy2020AnII,zhang2021token} & $8{\times}1{\times}1$ & $62.6$ \\
TokShift (HR)~\cite{zhang2021token} & $8{\times}1{\times}1$ & $65.8$ \\
LAPS (H)~\cite{zhang2021token} & $32{\times}1{\times}1$ & $66.1$ \\
\midrule
\multicolumn{3}{c}{\textit{MLPs}} \\
\midrule
PosMLP-Video-L~\cite{Hao2024PosMLPVideoSA} & $16{\times}1{\times}1$ & $72.5$ \\
\midrule
\multicolumn{3}{c}{\textit{Modern ConvNet}} \\
\midrule
\rowcolor{gray!20}
\textbf{VideoSTORM (ours)} & $16{\times}1{\times}1$ & $\mathbf{72.95}$ \\
\bottomrule
\vspace{-2.em}
\end{tabular}
\end{table}

\subsection{Ablation Studies}
\label{sec:ablation}

We study the design choices of VideoSTORM on Diving48, a temporal and challenging dataset, with $16$ frames unless stated otherwise. The baseline contains only the STLK blocks, without our temporal positional encoding or STORM. The gains $\Delta$ are measured with respect to the baseline. The results are grouped in Tab.~\ref{tab:ablation}.

\begin{table*}[t]
\centering
\footnotesize
\setlength{\tabcolsep}{3pt}
\begin{subtable}[t]{0.48\textwidth}
\centering
\vspace{-1.em}
\caption{Components.}
\label{tab:abl_components}
\begin{tabular}{lcccc}
\toprule
Model & Temporal pos. enc. & STORM & Top-1 & $\Delta$ \\
\midrule
Baseline & $\times$ & $\times$ & $87.90$ & -- \\
\; + Temporal pos. enc. & \checkmark & $\times$ & $89.40$ & $+1.50$ \\
\rowcolor{gray!20}
\textbf{VideoSTORM} & \checkmark & \checkmark & $\mathbf{91.52}$ & $+3.62$ \\
\bottomrule
\end{tabular}
\end{subtable}
\hfill
\begin{subtable}[t]{0.48\textwidth}
\centering
\vspace{-1.em}
\caption{Temporal kernel of STLK.}
\label{tab:abl_kernel}
\begin{tabular}{lcccc}
\toprule
Kernels & Size $k$ & Dilation $r$ & Top-1 & $\Delta$ \\
\midrule
Dense & $[5,13,7,11,15]$ & $[1,1,1,1,1]$ & $87.61$ & -- \\
\rowcolor{gray!20}
\textbf{Dilated (ours)} & $[5,7,3,3,3]$ & $[1,2,3,5,7]$ & $\mathbf{89.40}$ & $+1.79$ \\
\bottomrule
\end{tabular}
\end{subtable}

\vspace{.8em}

\begin{subtable}[t]{0.48\textwidth}
\centering
\caption{Top-down module.}
\label{tab:abl_module}
\begin{tabular}{lccc}
\toprule
Module & Context & Top-1 & $\Delta$ \\
\midrule
Baseline + temporal pos. enc. & -- & $89.40$ & $+1.50$ \\
\midrule
Dynamic conv. (NATTEN) & $\times$ & $90.20$ & $+2.30$ \\
SDPA & $\times$ & $90.51$ & $+2.61$ \\
Dynamic conv. (NATTEN) & \checkmark & $90.66$ & $+2.76$ \\
SDPA & \checkmark & $90.95$ & $+3.05$ \\
\rowcolor{gray!20}
\textbf{STORM (ours)} & \checkmark & $\mathbf{91.52}$ & $+3.62$ \\
\bottomrule
\end{tabular}
\end{subtable}
\hfill
\begin{minipage}[t]{0.48\textwidth}
\begin{subtable}[t]{0.575\linewidth}
\centering
\caption{Auxiliary loss weight.}
\label{tab:abl_aux}
\begin{tabular}{lccc}
\toprule
$\lambda$ & Prediction from & Top-1 & $\Delta$ \\
\midrule
$1.0$ & STLK + STORM & $89.50$ & $+1.60$ \\
$0.5$ & STLK + STORM & $90.00$ & $+2.10$ \\
$0.1$ & STLK + STORM & $91.00$ & $+3.10$ \\
\rowcolor{gray!20}
$\mathbf{0.0}$ & \textbf{STORM} & $\mathbf{91.52}$ & $+3.62$ \\
\bottomrule
\end{tabular}
\end{subtable}
\hfill
\begin{subtable}[t]{0.40\linewidth}
\centering
\caption{Temporal scalability.}
\label{tab:abl_scalability}
\includegraphics[width=\linewidth]{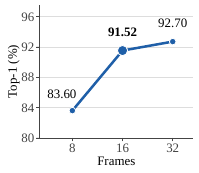}
\end{subtable}
\end{minipage}
\caption{\textbf{Ablation studies on Diving48.} Each component of VideoSTORM contributes to the final accuracy.}
\vspace{-1.em}
\label{tab:ablation}
\end{table*}

\noindent\textbf{Contribution of each component} (Tab.~\ref{tab:abl_components}). Starting from $87.90\%$, our temporal positional encoding brings $+1.50$ points ($89.40\%$). STORM then brings $+2.12$ points and raises the accuracy to $91.52\%$, i.e., $+3.62$ points in total. STORM is the component that contributes the most.

\noindent\textbf{Temporal kernel design in STLK} (Tab.~\ref{tab:abl_kernel}). We compare two kernels with the same effective receptive field ($[5,13,7,11,15]$). The small dilated kernels $[5,7,3,3,3]$, with dilations $[1,2,3,5,7]$, reach $89.40\%$, against $87.61\%$ for dense kernels, i.e., $+1.79$ points. At equal temporal extent, the gain therefore comes from how this extent is reached.

\noindent\textbf{Top-down modulation in STORM} (Tab.~\ref{tab:abl_module}). To isolate the contribution of STORM, we replace its attention module by dynamic convolutions (NATTEN), then by SDPA attention, keeping the rest of the architecture intact. Each is evaluated with and without the deep context fed back to the local features. Three observations emerge. First, adding a modulation module to the baseline equipped with our temporal positional encoding already improves the results: dynamic convolutions reach $90.20\%$ ($+0.80$ points over $89.40\%$) and SDPA $90.51\%$ ($+1.11$ points). Second, feeding the deep context back to the local features brings a comparable gain to both operators, $+0.46$ and $+0.44$ points ($90.66\%$ and $90.95\%$): the top-down signal is useful whichever operator exploits it. Third, STORM reaches $91.52\%$. It outperforms dynamic convolutions with context by $0.86$ points and SDPA with context by $0.57$ points. These three configurations share the same architecture and the same context. The difference therefore comes from how STORM exploits this context: it relates positions within the same frame (spatial attention), follows each position through time (temporal attention), and relates a moving object to itself from one frame to another (spatio-temporal attention).

\noindent\textbf{Auxiliary loss} (Tab.~\ref{tab:abl_aux}). The auxiliary loss, weighted by $\lambda$, supervises the output of STLK. At $\lambda{=}0$, the classification depends only on the final output of STORM. At $\lambda{>}0$, the prediction relies on both the output of STLK and that of STORM. The accuracy is $91.52\%$ at $\lambda{=}0$, then $91.00\%$, $90.00\%$, and $89.50\%$ at $\lambda{=}0.1$, $0.5$, and $1.0$. On Diving48, a temporal dataset, relying on the final output alone, which benefits from the global context, therefore gives the best results. All values of $\lambda$ remain above the baseline ($87.90\%$).

\noindent\textbf{Temporal scalability} (Fig.~\ref{tab:abl_scalability}). The temporal receptive field of STLK adapts to the clip length, up to $T{-}1$ frames. The accuracy grows with the number of frames: $83.60\%$ at $8$ frames, $91.52\%$ at $16$, and $92.70\%$ at $32$ ($+7.92$, then $+1.18$ points). VideoSTORM thus exploits longer clips.

\noindent\textbf{Summary.} Each design element matters: our temporal positional encoding and the dilated kernels of STLK, the deep context fed back to the local features, the spatio-temporal attention of STORM, and the prediction from the final output. These results answer the question raised in the introduction: a model can re-weight its local dynamics using a spatio-temporal summary of the action, without going through the whole network again.

\vspace{-1.em}
\subsection{Qualitative Results on Diving48}
\label{sec:qualitative}

\begin{figure}[t]
\centering
\includegraphics[width=\columnwidth]{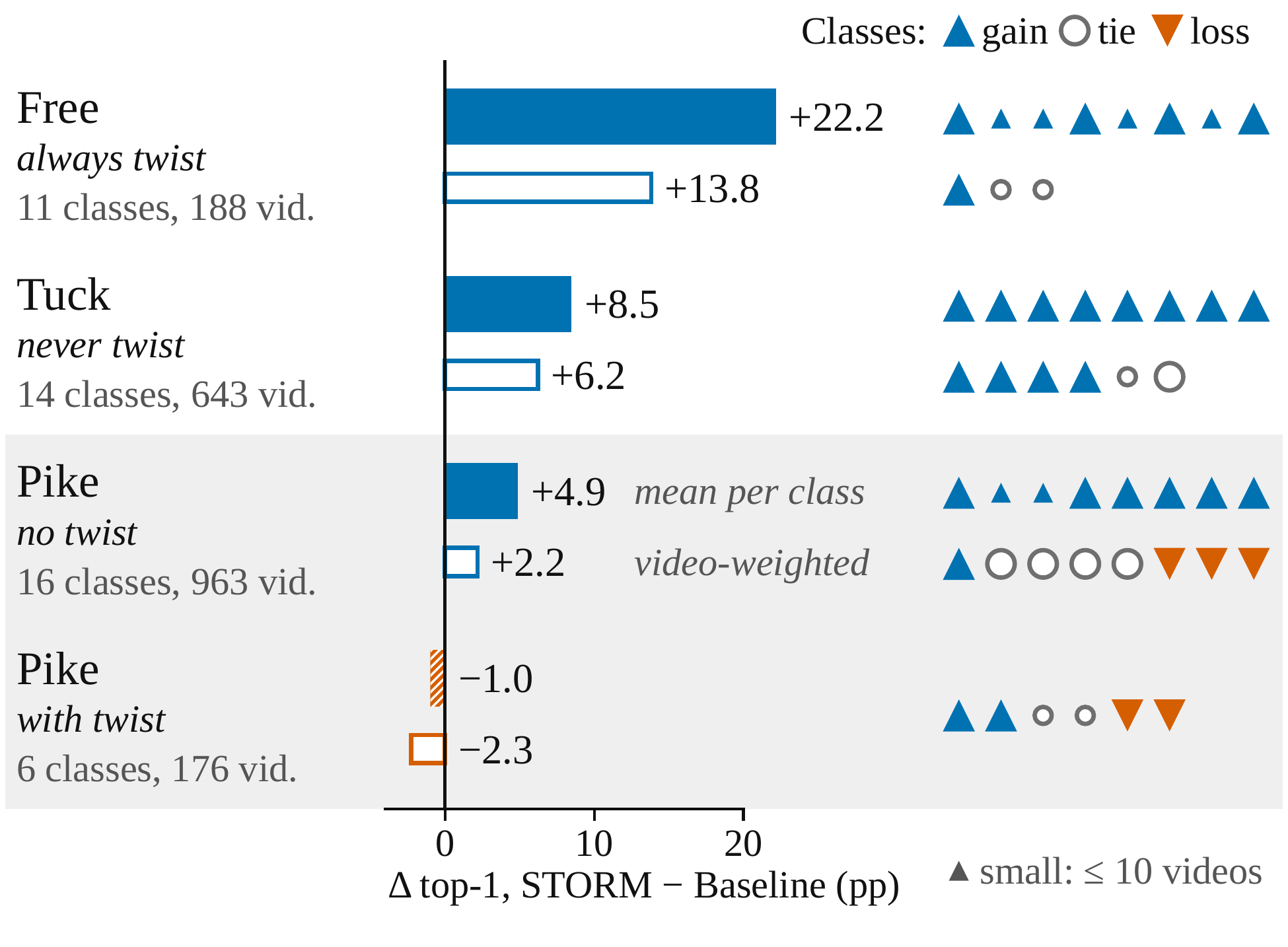}
\vspace{-2.5em}
\caption{Effect of STORM on Diving48, by body position and presence of a twist ($47$ evaluated classes). Filled bars: mean change in top-1 accuracy per class; outlined bars: change weighted by the number of videos. Each marker is one class ($\blacktriangle$ gain, $\circ$ tie, $\blacktriangledown$ loss; small markers: at most $10$ test videos). Gains are largest on Free and Tuck, where the position fixes the twist; all five losses fall in Pike, the only position with and without twist.}
\vspace{-1.em}
\label{fig:qualitative}
\end{figure}

Figure~\ref{fig:qualitative} compares the model with and without STORM on the $47$ Diving48 classes that have test videos, grouped by body position and by the presence of a twist. The gain follows the position: $+22.2$\,pp on Free and $+8.5$\,pp on Tuck (mean per class), against $+4.9$\,pp on Pike without twist. The ordering is unchanged when classes are weighted by their number of videos ($+13.8$, $+6.2$ and $+2.2$\,pp); the gain on Free is then smaller, since six of its eleven classes have at most ten test videos.

No class of Free or Tuck is degraded: STORM improves $21$ of these $25$ classes and leaves the other $4$ unchanged. In both positions, the body position followed along the dive already fixes whether the dive contains a twist (always for Free, never for Tuck). In Pike, both cases coexist and the position followed over time does not distinguish them: STORM improves $11$ of the $22$ classes, leaves $6$ unchanged and degrades $5$, with no gain on Pike with twist ($-1.0$\,pp mean per class, i.e., $4$ fewer videos out of $176$ correctly classified). This profile is consistent with a spatio-temporal model that exploits how the body position evolves over time: STORM contributes most where this evolution is informative about the class. Per-class results are given in (\hyperref[sec:supp:qualitative]{Appendix}).

\section{Conclusion}
\label{sec:conclusion}

We presented VideoSTORM, a modern hybrid ConvNet that combines a bottom-up spatio-temporal modeling (STLK), whose dilated-kernel temporal branch spans up to the whole duration of the clip, with a top-down spatio-temporal modeling (STORM) that modulates the features from a deep context, together with our temporal positional encoding. On Kinetics-600, VideoSTORM is the first model under $10$ TFLOPs to reach $89.7\%$ ($6.19$ TFLOPs), ahead of UniFormerV2-L/14 ($89.1\%$, $18.80$ TFLOPs) and VideoMAE V2-g ($88.8\%$, $38.16$ TFLOPs), whose cost is three to six times higher. It obtains $91.52\%$ on Diving48 and competitive results on the four other datasets. The ablations show that each component contributes: our temporal positional encoding brings $+1.50$ points, STORM $+2.12$ points, and dilated kernels outperform dense kernels by $1.79$ points. With the same deep context, STORM outperforms dynamic convolutions and SDPA attention by $0.86$ and $0.57$ points, so the gain does not come from the context alone. The accuracy increases with the number of frames without modifying the architecture ($83.60\%$, $91.52\%$ and $92.70\%$ at $8$, $16$ and $32$ frames). On Diving48, STORM brings no mean gain on Pike with twist, where the body position, even followed through time, is shared by dives with and without twist and where the appearance is not enough to tell them apart; understanding how to resolve this ambiguity, and extending the per-class analysis to the other datasets to better identify where STORM helps most, remains to be done. We hope that the association of a bottom-up temporal modeling and a top-down modulation will become a common component of modern ConvNets.


\section*{Acknowledgments}
This work received partial support from Distech Controls Inc., the Natural Sciences and Engineering Research Council of Canada, the Digital Research Alliance of Canada, and MITACS.

%% file: sec/X_suppl.tex
\appendix
\clearpage
\setcounter{page}{1}
\maketitlesupplementary

This supplementary material provides implementation details (Sec.~\ref{sec:supp:impl}), architecture details (Sec.~\ref{sec:supp:arch}), an extended qualitative analysis on Diving48 (Sec.~\ref{sec:supp:qualitative}), and additional Grad-CAM visualizations (Sec.~\ref{sec:supp:gradcam}).

\section{Implementation details}
\label{sec:supp:impl}

\paragraph{Training.}
Tab.~\ref{tab:supp:hparams} lists the hyperparameters shared by all datasets, and Tab.~\ref{tab:supp:dataset} those that depend on the dataset. The weights used for initialization on each dataset are given in the Pretrain column of the main tables (Sec.~\ref{sec:sota}).

\begin{table}[!htb]
\centering
\small
\begin{tabular}{@{}ll@{}}
\toprule
Hyperparameter & Value \\
\midrule
Optimizer & AdamW \\
Weight decay & $0.05$ \\
Learning rate & $8\times10^{-4}$ \\
Learning rate (pretrained) & $8\times10^{-5}$ \\
Schedule & warmup (5 ep.), cosine \\
Minimum learning rate & $\text{lr}/100$ \\
Gradient clipping & $1.0$ \\
Drop path rate & $0.1$ \\
Effective batch size & $256$ ($8{\times}4{\times}8$) \\
Mixup / CutMix / switch prob. & $0.8$ / $1.0$ / $0.5$ \\
Label smoothing & $0.1$ \\
Color jitter / grayscale / flip & $0.8$ / $0.2$ / $0.5$ \\
Precision & bf16, SyncBN \\
Frame sampling & uniform (TSN-style) \\
Input resolution & $224^2$ \\
\bottomrule
\end{tabular}
\caption{\textbf{Hyperparameters shared by all datasets.} The effective batch size is videos per GPU $\times$ GPUs $\times$ gradient accumulation steps.}
\label{tab:supp:hparams}
\end{table}

\begin{table}[!htb]
\centering
\small
\begin{tabular}{@{}lcccc@{}}
\toprule
Dataset & Epochs & Frames & Views & $\lambda$ \\
\midrule
Kinetics-600 & $30$ & $16$ & $16{\times}3{\times}4$ & $1$ \\
Kinetics-400 & $30$ & $16$ & $16{\times}3{\times}4$ & $1$ \\
Diving48 & $120$ & $16$ & $16{\times}1{\times}1$ & $0$ \\
UCF101 & $120$ & $8$ & $8{\times}3{\times}1$ & $1$ \\
HMDB51 & $120$ & $8$ & $8{\times}3{\times}1$ & $1$ \\
EGTEA Gaze+ & $120$ & $16$ & $16{\times}1{\times}1$ & $1$ \\
\bottomrule
\end{tabular}
\caption{\textbf{Dataset-specific settings.} Views are denoted frames$\times$crops$\times$clips. $\lambda$ is the weight of the auxiliary head (Sec.~\ref{sec:supp:arch}); $\lambda=0$ disables it.}
\label{tab:supp:dataset}
\end{table}

\paragraph{Evaluation and hardware.}
At test time, each video is evaluated on several views, denoted frames$\times$crops$\times$clips, and the softmax probabilities are averaged over views. The reported TFLOPs follow
\begin{equation}
\begin{aligned}
\mathrm{TFLOPs}_{\mathrm{reported}}
&= \mathrm{TFLOPs}_{\mathrm{view}} \times N_{\mathrm{views}}\\
&= \mathrm{TFLOPs}_{\mathrm{view}} \times N_{\mathrm{crops}} \times N_{\mathrm{clips}},
\end{aligned}
\end{equation}
with $N_{\mathrm{views}}=12$ ($3$ crops $\times$ $4$ clips) on Kinetics-600 and Kinetics-400, $3$ ($3$ crops $\times$ $1$ clip) on UCF101 and HMDB51, and $1$ on Diving48 and EGTEA Gaze+. TFLOPs therefore depend on the dataset, because the evaluation protocols differ. All experiments run on $4$ NVIDIA A100 GPUs ($40$~GB) with two AMD EPYC 7413 CPUs ($24$ cores each).

\section{Architecture details}
\label{sec:supp:arch}

\paragraph{Stage configuration.}
Tab.~\ref{tab:supp:arch} gives the configuration of each stage of VideoSTORM (see Sec.~\ref{sec:method}). STORM blocks use $8$ attention heads in the first sub-stage and $16$ in the second, an FFN of ratio $4$ with a $3{\times}3{\times}3$ depthwise convolution, and a $13{\times}13$ large-kernel branch. Their local mixing and fusion convolutions are also depthwise $3{\times}3{\times}3$.

\begin{table}[!htb]
\centering
\small
\setlength{\tabcolsep}{4pt}
\begin{tabular}{@{}lcccc@{}}
\toprule
Stage & Res. & Width & Blocks & Spatial kernel \\
\midrule
STLK1 & $1/4$ & $128$ & $3$ & $3{\times}3$ \\
STLK2 & $1/8$ & $256$ & $3$ & $13{\times}13$ \\
STLK3 & $1/16$ & $512$ & $27$ & $(13,3,3){\times}9$ \\
STLK4 & $1/32$ & $1024$ & $3$ & $13{\times}13$ \\
\midrule
STORM1 & $1/16$ & $512$ ($+256$ ctx.) & $10$ & $13{\times}13$ \\
STORM2 & $1/32$ & $1024$ ($+256$ ctx.) & $4$ & $13{\times}13$ \\
\bottomrule
\end{tabular}
\caption{\textbf{Stage configuration of VideoSTORM.} Res.: resolution relative to the input. ctx.: channels of the deep context. In STLK3, the pattern of three kernel sizes is repeated $9$ times.}
\label{tab:supp:arch}
\end{table}

\begin{figure*}[!t]
\centering
\includegraphics[width=\textwidth]{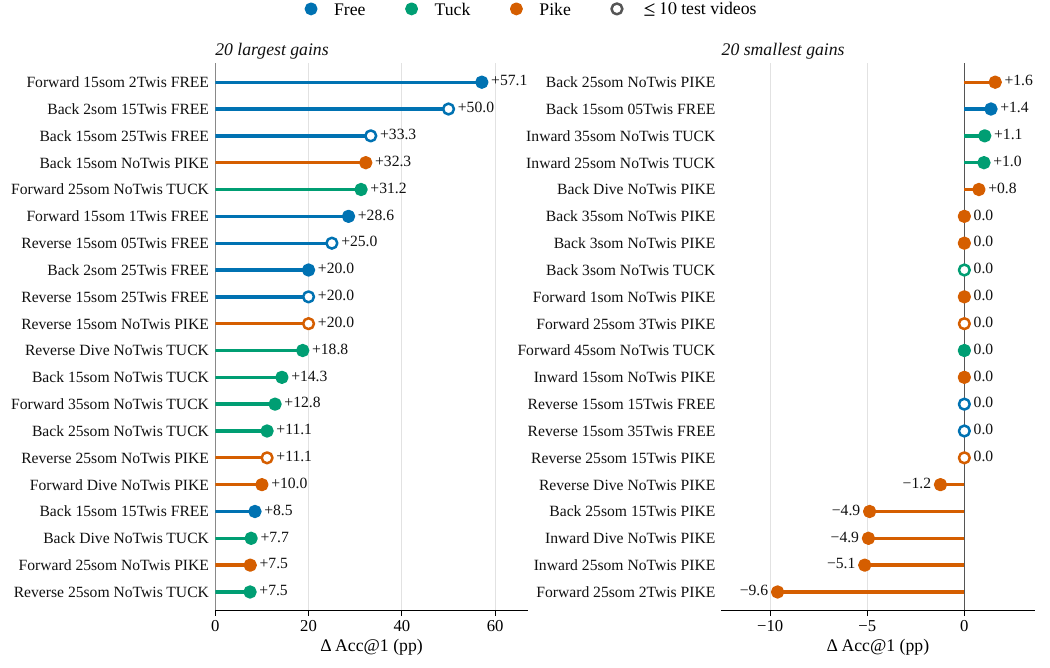}
\caption{\textbf{Per-class effect of STORM on Diving48.} Variation of top-1 accuracy with STORM on the $20$ classes where it helps most (left) and least (right), colored by body position. Open markers denote classes with at most $10$ test videos.}
\label{fig:supp:perclass}
\end{figure*}

\paragraph{Temporal kernel of STLK.}
The temporal kernel adapts to the number of frames $T$ and covers up to $T-1$ frames,
\begin{equation}
k_t = \min\!\big(2\lfloor (T-1)/2 \rfloor + 1,\; 31\big),
\end{equation}
decomposed into dilated branches that are merged at inference. Tab.~\ref{tab:supp:temporal} gives the three configurations used in the scalability study.

\begin{table}[!htb]
\centering
\small
\begin{tabular}{@{}cccc@{}}
\toprule
$T$ & $k_t$ & Kernel sizes & Dilations \\
\midrule
$8$ & $7$ & $[5,3,3]$ & $[1,2,3]$ \\
$16$ & $15$ & $[5,7,3,3,3]$ & $[1,2,3,5,7]$ \\
$32$ & $31$ & $[5,9,3,3,3,3]$ & $[1,3,5,7,10,15]$ \\
\bottomrule
\end{tabular}
\caption{\textbf{Temporal branches of STLK} for $T=8$, $16$ and $32$ frames.}
\label{tab:supp:temporal}
\end{table}

\paragraph{Temporal positional encoding.}
VideoSTORM uses a learned temporal positional encoding in three places. A learned temporal embedding is added to the input features. In the temporal attention of STORM, learned terms are added to the queries and keys, but not to the values. A learned relative bias per head is added to the attention logits. All of these are zero-initialized and linearly interpolated when the number of frames $T$ changes.

\paragraph{Auxiliary head.}
An auxiliary head, made of batch normalization, spatial average pooling and a linear layer, is applied to the output of the last STLK stage. Its logits are averaged over frames, and its loss is weighted by $\lambda$ (Tab.~\ref{tab:supp:dataset}). It is used only during training and is removed at inference.

\section{Extended qualitative analysis on Diving48}
\label{sec:supp:qualitative}

A Diving48 class is defined by four attributes: the take-off (Forward, Back, Reverse, Inward), the number of somersaults, the number of twists, and the body position. We distinguish four positions. In the \emph{tuck} position, the body is bent at the hips and knees, with the thighs against the chest. In the \emph{pike} position, the body is bent at the hips only, with the legs straight. In the \emph{straight} position, the body is fully extended. The \emph{free} position is not a posture of its own, but a category that allows a mix of positions within one dive. According to the FINA rules, the free position is used only for twisting dives: a twist requires a nearly straight body at some point of the flight, so the diver may pike or tuck during the somersaults before straightening for the twist.

In the Diving48 label set, all $11$ free classes include a twist, none of the $14$ tuck classes does, and the $22$ pike classes are split between $16$ without twist and $6$ with twist (Tab.~\ref{tab:supp:positions}). The single straight class has no test video and is excluded from the analysis.

\begin{table}[!htb]
\centering
\small
\begin{tabular}{@{}lccc@{}}
\toprule
Position & Classes & No twist & With twist \\
\midrule
Free & $11$ & $0$ & $11$ \\
Pike & $22$ & $16$ & $6$ \\
Tuck & $14$ & $14$ & $0$ \\
Straight & $1$ & $1$ & $0$ \\
\midrule
Total & $48$ & $31$ & $17$ \\
\bottomrule
\end{tabular}
\caption{\textbf{Diving48 classes by body position and twist.}}
\label{tab:supp:positions}
\end{table}

\paragraph{Per-class gains.}
Fig.~\ref{fig:supp:perclass} shows, for the $47$ evaluated classes, the $20$ largest gains (left) and the $20$ smallest (right); the $7$ intermediate classes have gains between $+2.3$ and $+7.1$ points. The largest gains are spread over the three positions: the top $20$ contain $8$ of the $11$ free classes, $7$ of the $14$ tuck classes and $5$ of the $22$ pike classes, all of which are without twist. Six of them have at most $10$ test videos. The smallest gains are dominated by pike classes ($13$ of the bottom $20$). STORM degrades only $5$ classes, all of them pike: $3$ without twist ($-1.2$, $-4.9$, $-5.1$) and $2$ with twist ($-9.6$, $-4.9$). Ten classes are unchanged, $3$ of them already at $100\%$ for both models. The $6$ Inward classes, all without twist, have a mean change of $-0.95$ points: it is positive for tuck ($+1.0$ to $+2.3$), and $0.0$, $-4.9$ and $-5.1$ for pike. These results complement Sec.~\ref{sec:qualitative} of the main paper.

\section{Grad-CAM visualizations}
\label{sec:supp:gradcam}

\begin{figure*}[p]
\centering
\includegraphics[width=0.85\textwidth]{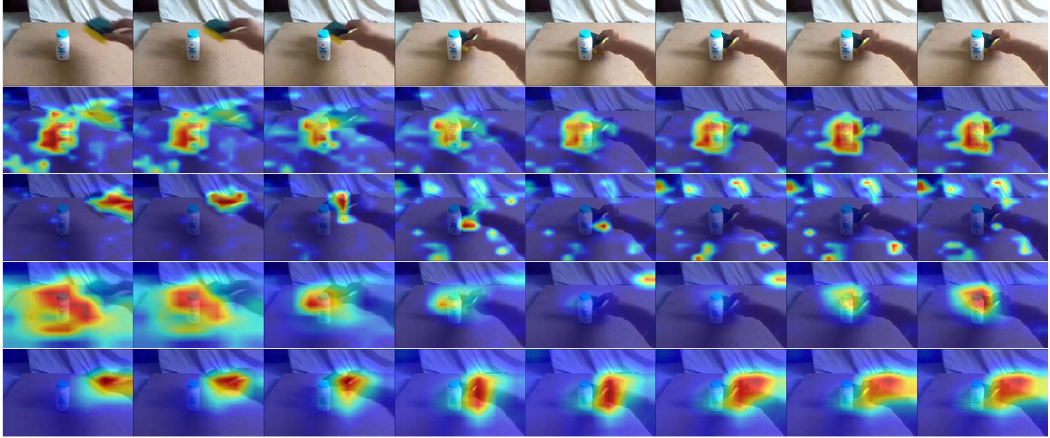}\\[1pt]
{\small (a) \textit{Pretending to put something behind something}}\\[5pt]
\includegraphics[width=0.85\textwidth]{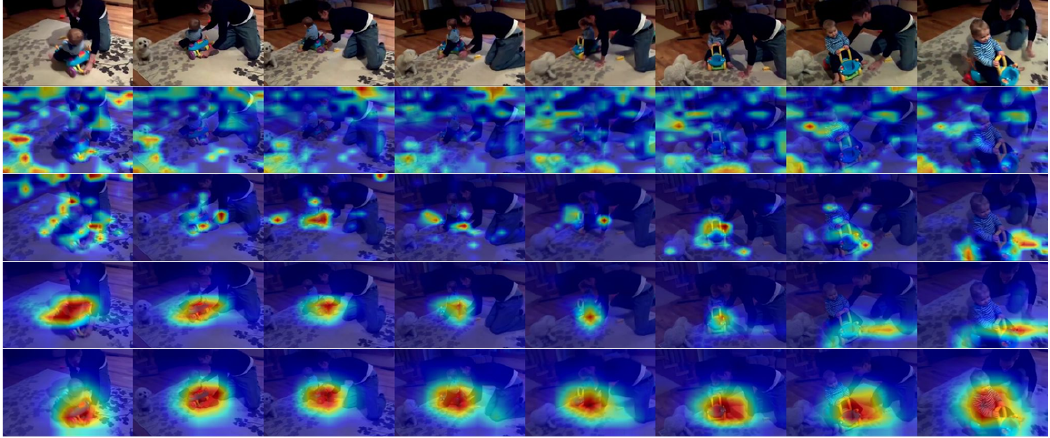}\\[1pt]
{\small (b) \textit{Pushing car}}\\[5pt]
\includegraphics[width=0.85\textwidth]{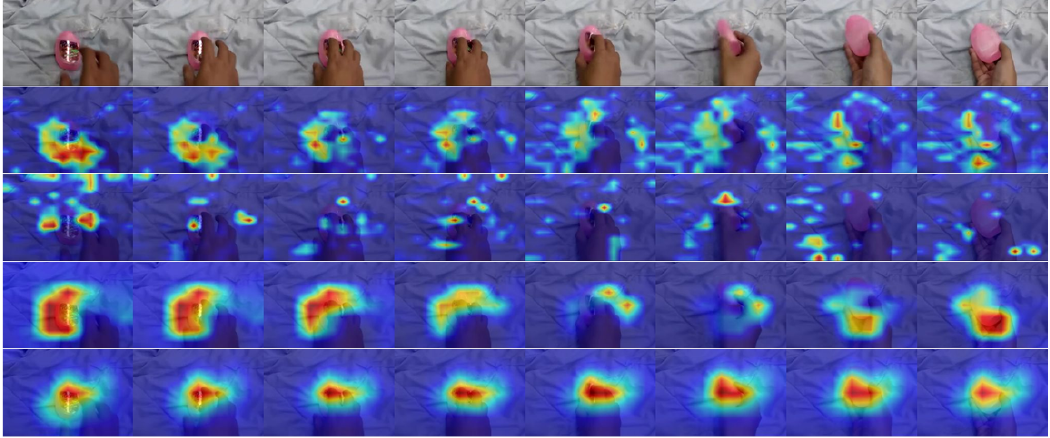}\\[1pt]
{\small (c) \textit{Pretending to turn something upside down}}
\caption{\textbf{Grad-CAM visualizations.} For each video, rows from top to bottom: input frames, VideoMAE-B, VideoMamba-B, UniFormer-B, and VideoSTORM. The maps of VideoSTORM follow the hand and the moved object (a), stay centered on the child and the toy (b), and follow the manipulated object (c).}
\label{fig:supp:gradcam}
\end{figure*}

Fig.~\ref{fig:supp:gradcam} shows Grad-CAM maps on three videos. For each video, the rows show, from top to bottom, the input frames ($8$), VideoMAE-B~\cite{tong2022videomae}, VideoMamba-B~\cite{park2024videomamba}, UniFormer-B~\cite{Li2022UniFormerUT}, and VideoSTORM. The maps of VideoSTORM stay centered on the zone where the action takes place and follow it from one frame to the next, which illustrates its spatio-temporal modeling. In \textit{Pretending to put something behind something} (a), VideoSTORM follows the hand and the moved object. In \textit{Pushing car} (b), it stays centered on the child and the toy. In \textit{Pretending to turn something upside down} (c), it follows the manipulated object.

\section*{LLM Usage Statement}

We used large language models, especially Claude (Anthropic) and ChatGPT (OpenAI), as assistants for editing or refining the content we produced. This involved writing and editing text (language, restructuring, drafting prose, related work and citations); editing the code and implementation; and updating the figures, diagrams and visual material.

\clearpage